\documentclass[runningheads]{llncs}

\usepackage[T1]{fontenc}
\usepackage{graphicx}
\usepackage{xurl}
\usepackage{hyperref}  
\usepackage{amssymb}
\usepackage{amsmath}
\usepackage{algorithm}
\usepackage{algorithmic}
\usepackage{subcaption}
\usepackage{graphicx}
\usepackage[numbers,sort&compress]{natbib} 
\usepackage{textcomp, soul, xspace}
\usepackage{booktabs}
\usepackage{makecell}
\usepackage{siunitx}
\usepackage{pifont}
\newcommand{\etal}{{\em et al.}\xspace}

\newcommand{\BfPara}[1]{\vspace{1ex}\noindent\textbf{#1.}\xspace}

\begin{document}
\AddToHookNext{shipout/foreground}{%
  \setlength{\unitlength}{1in}%
  \put(1.85,-0.9){\includegraphics[height=0.4in]{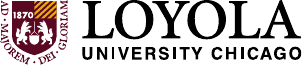}}%
  \put(6.65,-0.9){\makebox(0,0)[br]{\includegraphics[height=0.4in]{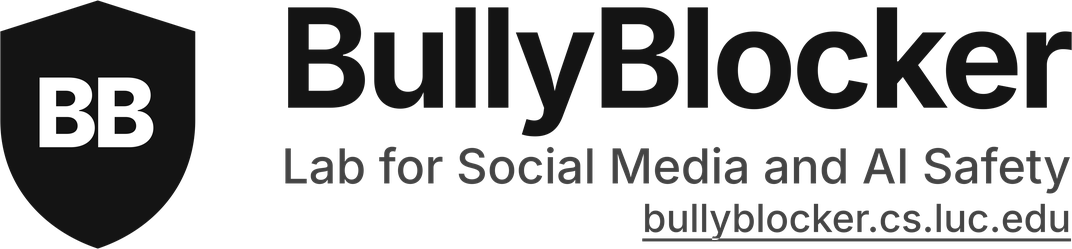}}}%
}
\title{It’s Not Just Bullying, It’s Who Does What: Context-aware Cyberbullying Role Detection}

%
%
\author{Manuel Sandoval\inst{1}\and
	Arslan Bisharat\inst{1} \and
	Mohammed Abuhamad\inst{1} \and
	\\Deborah L. Hall \inst{2} \and
	Yasin N. Silva\inst{1}}
\authorrunning{M. Sandoval et al.}
%
 \institute{Loyola University Chicago \and Arizona State University
    \\\{msandovalmadrigal, marslan, mabuhamad, ysilva1\}@luc.edu\\
    d.hall@asu.edu
 }
%
\maketitle

\begin{abstract}
While prior work has produced effective models for detecting cyberbullying content, less attention has been given to identifying the distinct roles: bully, bully assistant, victim, victim defender, and passive bystander.
In addition, existing cyberbullying role taxonomies overlook a crucial behavioral distinction: whether victims and defenders themselves respond aggressively or non-aggressively.
We present three contributions toward fine-grained cyberbullying role detection on Instagram.
First, we introduce a new human-annotated dataset of 35,000+ Instagram comments across 439 posts.
Each comment is annotated for previously defined roles while distinguishing aggressive from non-aggressive victims and defenders.
Second, we benchmark contemporary commercial large language models (e.g., OpenAI GPT, Claude, Grok) against the gold standard of human annotators.
Third, we fine-tune transformer-based classifiers for the expanded taxonomy, alongside reimplementations of prior role-detection models on this dataset, with our best model achieving a weighted F1 score of 0.703.
We further analyze how classification performance varies with the amount of preceding conversational context, revealing that role detection is highly sensitive to conversational window size.
These results highlight the feasibility of fine-grained role detection and its potential to inform role-specific interventions for healthier online social networks.
We believe these contributions are especially important for researchers developing agent-based models of cyberbullying and for those deploying language models to annotate cyberbullying datasets.
\end{abstract}

\section{Introduction} \label{sec:introduction}
Approximately 15\% of K-12 students experience cyberbullying victimization, with outcomes that can extend as far as suicide attempts \cite{bully_stat}.
While prior research has focused on detecting whether cyberbullying is occurring, less attention has been devoted to detecting the roles of individuals involved in cyberbullying interactions \cite{rathnayake-etal-2020-enhancing, jacobs2022automatic}.
Accurate cyberbullying role identification is essential.
Parents, teachers, and social media moderators cannot deploy role-specific interventions such as supporting victims, de-escalating aggressors, or empowering defenders without first knowing who is doing what.

The three previous role-detection approaches \cite{jacobs2022automatic,rathnayake-etal-2020-enhancing,ContextTarget} use the AMiCA dataset \cite{van2018automatic} and consider the following roles: Harasser (Bully), Victim, Bystander-assistant (Bully Assistant), Bystander-defender (Victim Defender), and Bystander (Passive Bystander).
As \cite{ContextTarget} showed, models demonstrate the greatest confusion when attempting to interpret language in the gray zone of aggressive responses, i.e., when victims and defenders respond with aggressive tones.
Hence, we believe there is a need for more nuanced variations of these roles, such as aggressive and non-aggressive variants of defenders and victims, as well as the ability to handle the structure of modern social media data.

Toward addressing this gap, we extended an Instagram dataset initially collected by \cite{BoulderInstagramDataset} with fine-grained, human-annotated, comment-level cyberbullying roles.
These roles are: \textbf{Bully}, \textbf{Aggressive Victim}, \textbf{Non-Aggressive Victim}, \textbf{Bully Assistant}, \textbf{Aggressive Defender}, \textbf{Non-Aggressive Defender}, and \textbf{Passive Bystander}. This expanded set will enable us to differentiate a victim who defends him- or herself by directing aggressive comments back at the bully (e.g., ``\textit{whatever, you freaking loser}'') from another who responds in a non-aggressive manner (e.g., ``\textit{please stop}'').
We also developed a set of zero-shot experiments using commercial-grade, API-based large language models (LLMs) from OpenAI, Anthropic, Meta, and xAI to: 1) determine how to best organize bullying role labels before presenting them to a model for role classification; 2) assess how different models perform; and 3) evaluate how the amount of conversation context impacts a model's role-classification performance.
In addition, we fine-tuned several pre-trained language models using the optimal configuration determined in the zero-shot phase of experiments to provide insight into how the approaches compare.
To our knowledge, this is the first effort to study how well commercial language models can distinguish between aggressive and non-aggressive victims and victim defenders.

\BfPara{Contributions} This paper makes the following contributions: (1) a publicly released Instagram dataset annotated with seven fine-grained cyberbullying roles at the comment level, capturing aggressive and non-aggressive behavioral variants absent from prior taxonomies; (2) an empirical study of annotation-organization configurations, identifying the setup that best supports downstream role classification; and (3) a comprehensive benchmark of zero-shot commercial LLMs and fine-tuned, pre-trained models on the proposed fine-grained cyberbullying roles.
\section{Related Work} \label{sec:related_work}

\BfPara{Cyberbullying Roles in the Social Sciences}
Empirical work in psychology has identified a number of distinct cyberbullying roles, with efforts aimed at moving beyond the simple dichotomy of \textit{bully} and \textit{victim}.
For example, previous work documented a more nuanced role, frequently referred to as \textit{bully-victim}, that sheds light on the greater tendency of cyberbullying victims (compared to victims of traditional, face-to-face bullying) to also perpetrate cyberbullying against others \cite{duality_of_cb}.
Other studies have emphasized the role of bystanders within cyberbullying interactions and point to the potential impact of bystanders on the exacerbation or mitigation of the cyberbullying instance \cite{bystander_roles_in_cb}.
For instance, prior research has identified the following roles within bullying interactions: \textit{bully}, \textit{victim}, \textit{bully assistant}, \textit{defender of the victim}, and \textit{bystander}~\cite{salmivalli_bullying_1996}, highlighting the potential for bystanders to remain passive or to intervene in ways that support the bully (e.g., bully assistant) or the victim (i.e., defender of the victim).
Notably, the actions performed by users taking on each distinct role can carry significant implications for the severity and outcomes of cyberbullying.
To illustrate, bystanders who witness cyberbullying and choose to remain passive observers can reinforce the bully's actions via implicit signaling that the bullying is either acceptable, funny, or even entertaining \cite{salmivalli_participant_2014}.
Relatedly, cues can be manifested through more indirect forms of social media behavior that may be tied to features specific to different social media platforms, such as the use of likes (Facebook, Instagram), upvotes (Reddit), reposting/retweeting (X, formerly Twitter), or choosing to follow a bully.
In contrast, users who witness cyberbullying interactions can intervene to directly or indirectly support the victim and help alleviate the negative effects of bullying \cite{bastiaensens2015can}.
A key aspect of cyberbullying roles that remains underexplored is the extent to which victims and bystanders engage in aggressive versus non-aggressive responses to bullying. In particular, whether victims “strike back” and how bystanders defend victims are important but understudied factors with implications for the escalation and psychological impact of cyberbullying.

\BfPara{Cyberbullying Detection via Machine Learning}
The detection of cyberbullying using machine learning approaches has been an active area of research for the past decade. Early work applied classical models such as SVM, Naïve Bayes, and logistic regression to binary classification (bullying versus non-bullying) \cite{MDavar2012}. Subsequent efforts employed deep learning methods, including CNN, LSTM, and BiLSTM architectures applied to a YouTube dataset \cite{dadvar2018cyberbullying}; network-aware models that incorporate features such as likes and follows \cite{cheng_pi-bully_2019}; and hierarchical representations that capture the temporal dynamics of social media sessions \cite{cheng_hierarchical_2019, lu_cheng_2021_hant}. Ziems \etal \cite{ziems_agg_rep_int_visb_2020} introduced a Twitter-based dataset labeled under a stricter definition of cyberbullying, requiring aggression, repetition, harmful intent, visibility, and power imbalance. Language models have also been applied to this task; for example, a fine-tuned BERT model achieved 94\% F1 on a Formspring dataset \cite{CyberbullyingBERT}. More recently, Kazemi \etal \cite{kazemi_synthetic_2025} explored language model-generated synthetic data and labels for cyberbullying detection. Using a WhatsApp dataset in which pre-adolescents engage in role-played conversations, they showed that BERT classifiers trained on synthetic data (75.8\%) or LLM-labeled authentic data (79.1\%) approach the gold-data baseline (81.5\%), though performance depends on the LLM and prompt design.

\BfPara{Cyberbullying Role Detection via Machine Learning}
There have been significantly fewer contributions in the sub-area of role detection.
To the best of our knowledge, the only available cyberbullying roles dataset is the Ask.fm-based AMiCa dataset collected by Van Hee \etal \cite{van2018automatic}.
Ask.fm was a Q\&A platform that operated between 2010 and 2024.
The AMiCa dataset contains 113,698 English and 78,387 Dutch posts collected in 2013.
Each post was annotated with the following cyberbullying roles: Harasser, Victim, Bystander-defender, and Bystander-assistant (supporting the bully).
Prior work used this dataset as the basis for LLM-based detection models.
Jacobs \etal \cite{jacobs2022automatic} proposed a fine-tuned version based on RoBERTa \cite{RoBERTa} for the English comments in AMiCa.
Other efforts include OffenseEval \cite{rathnayake-etal-2020-enhancing}, a two-stage model that uses three DistilBERTs \cite{sanh2020distilbert} in a cascade.
In the first stage, the initial DistilBERT decides whether a post constitutes bullying.
In the model's second stage, there are two role-specific DistilBERTs: the first takes bully posts and classifies the post as Harasser or Bystander-assistant, and the second classifies non-bullying posts as Bystander-defender or Victim.
Similarly, the authors in \cite{ContextTarget} modeled posts as context-target pairs, in which the model attempts to classify the role in the target (the question) with the answer (the context), and vice versa.

\section{Methods} \label{sec:methods}
\BfPara{Dataset}
Our work extended a 2016 cyberbullying Instagram dataset \cite{BoulderInstagramDataset}. The sessions in the dataset contain an initial post, an image, and a single-level sequence of comments. Using the Instagram API, the original dataset authors used snowball sampling with a random seed node to identify 41K Instagram users. The authors then filtered out sessions that lacked at least 15 comments and at least one profane word in the comment thread. From the remaining sessions, the authors randomly selected 2,218 and sent them to CrowdFlower for session-level cyberbullying labeling (five replicate annotations per session).

For our selection criteria, to avoid labeling comments with little evidence of cyberbullying content, we obtained comment annotations only for sessions where three or more of the original CrowdFlower annotators agreed that a post constituted cyberbullying.
This reduced the number of comments to annotate to 35,364 across 439 sessions.
We developed a survey annotation framework that produces HTML pages that deploy on Amazon Mechanical Turk (MTurk: https://www.mturk.com/). The HTML pages were designed to mimick the layout of an Instagram session but with additional annotation options.
Following the recommendations in \cite{hidden_cost_mturk}, we collected five replicate annotations per comment from US-based MTurk Master Workers with minimum 95\% approval rates and at least 1,000 completed Human Intelligence Tasks.
To ensure high-quality annotations, we embedded clear instructions with definitions and examples, plus three attention checks per session (one integrity verification and two disguised as comments needing annotation).
Annotators who failed these checks were excluded, and their surveys were re-released; five annotators were removed as a result of this process. Overall, 89 annotators participated in our study.

Our role taxonomy extends what’s been previously proposed by distinguishing between aggressive and non-aggressive victims and defenders. Specifically, human annotators were provided with the following role definitions: a Bully attacks, harasses, humiliates, or threatens others in the Instagram post.
A Bully Assistant observes the bullying and joins in attacking others.
An Aggressive Victim is someone who is attacked and responds aggressively.
A Non-Aggressive Victim either ignores the attacks or responds non-aggressively.
Aggressive Defenders of Victims support victims by responding aggressively to bullies.
Non-aggressive Defenders of Victims provide non-aggressive support.
Finally, a Passive Bystander is someone who has either not seen the bullying or has seen it and chosen to ignore it.

The survey guided annotators through two questions for each comment.
First, annotators determined whether a comment constituted cyberbullying.
Second, the annotators determined the comment's cyberbullying role.
This setup thus limited which roles were presented to annotators in the role-selection menu.
The cyberbullying role options were Bully, Aggressive Victim, and Aggressive Defender of Victim.
The non-cyberbullying roles were Passive Bystander, Non-Aggressive Victim, and Non-Aggressive Defender of Victim.

\BfPara{Role Annotation Pooling}
To gauge annotator agreement, we computed Krippendorff's $\alpha$ coefficient for the cyberbullying question ($\alpha = 0.512$) and for the role question ($\alpha = 0.337$).
With five annotators and six roles, we need an approach to select a representative role per comment-that is, a heuristic for pooling the annotations and breaking ties in contested votes.
To consolidate the five annotations into a single label per comment, we treat each annotation as a vote for a specific role; the role with the most votes becomes the comment label.
To break ties, we explored two sets of heuristics that operate together: the majority-selection heuristic determines which annotations contribute to the vote, while the tie-breaking heuristic selects a role when votes are evenly split.
We explored two variations of the majority heuristic: Simple Majority and Inner-Annotator Majority.
Simple Majority treats all five annotations as valid votes.
Inner-Annotator Majority counts role votes only from annotators whose answer to the initial cyberbullying question matches the majority.
For example, if three annotators selected "Yes" and two selected "No," only the three "Yes" annotators' role votes would count.
After deciding which annotations contribute to the label, we choose to break the remaining ties with a bias toward the \textit{rarer} role or the more \textit{common} role.
We believe this choice influences a given model's ability to predict the correct label for a comment accurately, but an important question is whether this component of the tie-breaking heuristics is better than breaking ties at random. Put another way, in a statistical sense, is our heuristic any better than using a coin flip (or a multi-sided die) to settle ties?
To investigate this, we validate each combination of heuristics using a Monte Carlo simulation that iterates over the dataset 2,000 times.
In each simulation run, we apply a pair of heuristics and then count the role votes.
For comments with contested votes, the simulation randomly selects one of the contested roles as the final label.
With the final labels, we then count the total number of comments assigned to each role in that iteration of the dataset.
This process can be viewed as a permutation test, with the per-role comment count as the test statistic.
Table \ref{tab:role_null_model_stats} summarizes the results of all 2,000 runs, with the simulated mean count and standard deviation per role.
This table shows that the choice between the rare and common tie-breaking heuristics leads to considerably different role distributions in the dataset and provides evidence that the heuristics significantly depart from breaking ties at random.
Regardless of the heuristic configuration, the class imbalance shown in this table presents a serious challenge when training a classifier, and it remains to be determined which heuristic better serves the models.

\BfPara{Zero-shot Optimal Configuration}
When humans moderate comments, they consider contextual information in their decisions. We introduce the same idea in our experiments via the \textit{context window}: the number of \textit{preceding} comments a model sees during classification. For the commercial, API-accessed models, through the system prompt (omitted here due to length but included in GitHub), we instruct the models that they are cyberbullying experts tasked with classifying Instagram comments by their cyberbullying roles, followed by a list of the roles and their definitions. Through the user prompt, the model obtains a list of at most $k + 1$ comments in their posted order in the format \texttt{username: text content}, where the last comment is the target comment to classify. For the fine-tuned models discussed later, we build context windows such that the input $x_i := ||(\text{[CLS]}, w_k(i), \text{[SEP]}, c_i)$, where $||$ is a concatenation operator and $w_k(i) = (c_1, \ldots, c_k)$ comprises the $k$ prior comments for comment $c_i$.
\newcommand{\std}[1]{{ $\pm #1$}}

\begin{table*}[h]
\caption{Dataset role counts per heuristic configuration. This table reports the rare and common deterministic heuristic role counts under each majority-selection configuration. It also reports the mean and standard deviation of comment counts per role from a Monte Carlo simulation ($n = 2,000$) that resolves contested role votes through random selection. The class-imbalance ratio for the Simple Majority is 207:1 (common) and 55:1 (rare), and 157:1 (common) and 60:1 (rare) under Inner-Annotator Majority.}
\centering
\sisetup{group-separator={,}, group-minimum-digits=4}
\begin{tabular}{@{}l
    S[table-format=5.2,table-space-text-post=\std{00.00}]
    S[table-format=5.0]
    S[table-format=5.0]@{}} 
\toprule
\multicolumn{4}{c}{Simple Majority} \\ \midrule
{Role} & {Mean Count (\,$\pm$\,Std. Dev.)} & {Common} & {Rare} \\ 
\cmidrule(l{2pt}r{2pt}){1-1} \cmidrule(l{2pt}r{2pt}){2-4}
Bully Assistant         &   217.50 \std{7.86}  &   105 &   362 \\
Aggressive Victim       &   349.85 \std{9.59}  &   228 &   488 \\
Non-aggressive Victim   &  1186.30 \std{19.48} &   756 &  1621 \\
Non-aggressive Defender &  1364.05 \std{10.26} &  1153 &  1530 \\
Aggressive Defender     &  1577.05 \std{18.51} &  1383 &  1725 \\
Bully                   &  9255.90 \std{18.94} &  9322 &  9161 \\
Passive Bystander       & 20690.35 \std{26.62} & 21694 & 19754 \\
\midrule
\multicolumn{4}{c}{Inner-Annotator Majority} \\ \midrule
{Role} & {Mean Count (\,$\pm$\,Std. Dev.)} & {Common} & {Rare} \\ 
\cmidrule(l{2pt}r{2pt}){1-1} \cmidrule(l{2pt}r{2pt}){2-4}
Bully Assistant         &   220.95 \std{7.63}  &   135 &   336 \\
Aggressive Victim       &   361.20 \std{7.02}  &   252 &   466 \\
Non-aggressive Victim   &  1247.45 \std{15.36} &   878 &  1674 \\
Non-aggressive Defender &  1406.90 \std{14.00} &  1248 &  1468 \\
Aggressive Defender     &  1530.80 \std{12.09} &  1334 &  1661 \\
Bully                   &  9187.05 \std{11.91} &  9579 &  8837 \\
Passive Bystander       & 20686.65 \std{12.84} & 21215 & 20199 \\
\bottomrule
\end{tabular}
\label{tab:role_null_model_stats}
\end{table*}

Building on this setup, a key goal of this study is to test the performance of current commercially available language models for bullying role classification. In theory, using a well-crafted prompt, these robust models can perform role classification without further modification. To this end, we performed a series of three zero-shot experiments to shed light on the optimal configuration of such models, compare current commercially available LLMs, and examine the impact of the context window on role classification performance. The first of these three experiments employed a $2^4$ full factorial design to investigate optimal role-pooling heuristics and the extent to which LLMs may benefit from additional context. The experimental factors were model choice (GPT-5 Mini, Claude Haiku 4.5), majority (simple, inner-annotator), tie-breaker (rare, common), and context (target comment only vs. target comment preceded by its context window). We replicated each experimental run four times to check for interaction effects and generate ranges for our estimates. To limit API expenses, in each run we selected at random $525$ comments ($75$ comments per cyberbullying role), and each comment was classified using individual stateless API calls. Using two models in this phase further increased our confidence in the generalizability of our experimental findings to other models.

\BfPara{Zero-shot: Model Comparison}
Using the best configuration identified in the first zero-shot experiment, we ran a cross-model comparison to find the best-performing model for role classification. From Anthropic, we evaluated Claude Haiku 4.5 (version 2025-10-01) and Claude Sonnet 4.5 (version 2025-09-29), which represent their lightweight and mid-tier offerings. We tested Llama 4 Scout and Llama 4 Maverick, two Meta models, accessing them via \url{together.ai}. From OpenAI, we included GPT-5 Mini and GPT-5 Nano (both version 2025-08-07), the smaller variants of the GPT-5 family. Finally, from xAI, we evaluated two configurations of Grok: Grok 4.1 Fast (non-reasoning) and Grok 4.1 Fast Reasoning.

\BfPara{Zero-shot: Extended Context}
For the final zero-shot experiment, we mirror the previously described random-sampling procedure and focus on a single model, Grok 4.1 Fast Reasoning. The goal of this experiment is to manipulate the size of the context window with $k \in \{0, 3, 5, 6, 12, 15\}$ (running eight replications per window size) to see how classification performance changes with context-window size.
This experiment uses fully saturated windows---that is, the randomly selected comments must have at least k prior comments. This avoids the scenario in which samples do not have a fully utilized context window (for example, the first comment posted in a thread).

\BfPara{Fine-tuning: Optimal Configuration}
In addition to the zero-shot experiments, we fine-tuned multiple pre-trained language models using session context windows and the simple majority plus common tie-breaking configuration.
To address class imbalance, we considered two competing approaches, each evaluated at context window sizes of $k \in \{0, 3, 6\}$ using MetaHateBERT \cite{meta_hart_bert}: weighted cross-entropy versus augmented text oversampling.
Employing a text-based oversampling technique is nontrivial when providing models with context.
To accurately capture the comment-thread nature of an Instagram session, we employed Grok 4.1 Fast Reasoning to create five replicate comment threads for each session.
We observed that requesting more than five replicates caused Grok to fail our output validation that catches hallucinations.
The prompt (omitted here due to space constraints but included in our GitHub code release) instructed the model to maintain the role classification of the paraphrased comments, preserve the communicated intent of the thread, and ensure that paraphrased comments were distinct from one another.
To prevent data leakage, we used stratified group k-fold cross-validation with five folds, with the session as the grouping unit. Furthermore, we included augmented comments only in the training set. The validation sets contained only the source (non-augmented) session comments to ensure that comments in the context windows of the validation set were never seen by the models during training.

\BfPara{Fine-tuning: Model Comparison}
 We used the optimal configuration to train the following models: BERT-base \cite{devlin2019bert}, RoBERTa-base \cite{RoBERTa}, DistilBERT-base \cite{sanh2020distilbert}, HateBERT \cite{caselli-etal-2021-hatebert}, MetaHateBERT \cite{meta_hart_bert}, DeBERTa-v3 \cite{debertav3}, and TwHIN-BERT-base \cite{zhang2022twhin}.
For fine-tuning, due to our hardware limits, we opted to use LoRA \cite{lora}, a technique that reduces the number of trainable-parameters while achieving competitive results with full fine-tuning.
Our oversampling pipeline produced 64,609 new comments with the following role distributions: Bully: 46,479; Aggressive Defender: 6,910; Non-Aggressive Defender: 5,760; Non-Aggressive Victim: 3,790; Aggressive Victim: 1,145; and Bully Assistant: 525.
For a window size of zero (classifying a single comment), the median input length across all models was 14 tokens, with an IQR of 8 to 27 tokens (IQR = 19).
At a window size of six (6 context comments plus the target comment), the median input length was 114 tokens, with an IQR of 70 to 188 tokens (IQR = 118).
Each pre-trained model supported a maximum input length of 512 tokens, indicating sufficient input capacity for every context window evaluated.

From the existing literature, we implemented three cyberbullying role models originally proposed for AMiCa, adapting their described designs only where necessary.
\textbf{Jacobs RoBERTa}: Frozen RoBERTa base with a single-layer classification head and softmax output.
Trained for four epochs using Adam (lr=2e-5, batch size=32) \cite{jacobs2022automatic}.
\textbf{Offense-Eval}: A two-stage ensemble of three frozen DistilBERTs with single-layer classification heads.
The first model triages comments into Bullying, Non-Bullying, or Passive Bystander.
Bullying comments route to a second model that classifies Aggressive Victim, Aggressive Defender, Bully, or Bully Assistant, while Non-Bullying comments route to a third to be classified as Non-aggressive Victim or Non-aggressive Defender.
This model was trained for two epochs using SGD (lr=2e-5, batch size=8) \cite{rathnayake-etal-2020-enhancing}.
\textbf{Context-Target}: Two unfrozen layers with a classification head (2048 units, ReLU, L2 regularization $\lambda_{reg}=0.09$, dropout=0.3).
The current comment serves as the target and the post caption as context ($\lambda=0.5$).
Trained for five epochs using Adam (lr=2e-5, batch size=32) \cite{ContextTarget}.

\section{Results and Discussion}\label{sec:results}
\begin{figure}[h]
  \centering
  \includegraphics[]{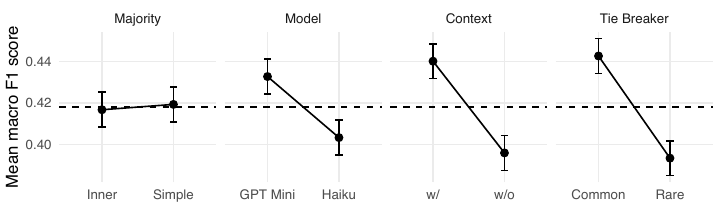}
  \caption{Main effects for the zero-shot configuration. This figure reports the main effects of the experimental factors by effect size: majority (inner-annotator, simple), model choice (GPT-5 Mini, Claude Haiku 4.5), context (with or without), and tie-breaker (common, rare). Macro F1 scores were computed from four replicates per run. Error bars show the 95\% confidence intervals, and the dashed line represents the average F1 score across all permutations.}
  \label{fig:main_effects_zero}
\end{figure}

\BfPara{Zero-shot: Optimal Configuration}
Fig. \ref{fig:main_effects_zero} shows the main effects for the zero-shot $2^4$ full-factorial experiment. The experimental factors are model choice, majority, tie-breaker, and context. These values can also be measured via the $\beta$ terms that result from fitting the following linear regression:
\begin{equation}
	\begin{split}
		\mathbb{E}\text{[Macro F1 score]} = & \beta_0 + \beta_1(\text{Majority}) + \beta_2(\text{Model}) \\
		                                    & + \beta_3(\text{Context}) + \beta_4(\text{TieBreaker})
	\end{split}
\end{equation}

From fitting the regression model, we obtain the following insights: The intercept is $\beta_0 = 0.418$, 95\% CI [0.412, 0.424], which is interpreted as the average classification performance across all configurations.
GPT-5 Mini outperformed Claude Haiku 4.5 ($2\beta_2 = -0.029$, 95\% CI [$-$0.041, $-$0.017]), additional context improved performance regardless of the model ($2\beta_3 = -0.044$, 95\% CI [$-$0.056, $-$0.032]), and the majority-selection heuristic showed no significant effect ($2\beta_1 = 0.003$, 95\% CI [$-$0.009, 0.014]).
The tie-break factor had the largest impact ($2\beta_4 = -0.049$, 95\% CI [$-$0.061, $-$0.037]), with the common heuristic outperforming the rare heuristic.
One potential interpretation is that the common tie-breaking heuristic, which favors roles such as Passive Bystander and Bully, better represents the true cyberbullying role label.
Alternatively, the more frequently occurring roles are less nuanced and hence easier to classify.
Together, these results suggest that model choice is important, prior comments provide influential context during classification, and the models’ beliefs align more closely with the common roles.

\BfPara{Zero-shot: Model Comparison}
As Table \ref{tab:f1-scores} shows, Grok 4.1 Fast Reasoning achieved the best average macro F1 (0.504), followed closely by GPT-5 Mini (0.482) and Claude Sonnet 4.5 (0.478); Llama 4 Scout (0.326) and Llama 4 Maverick (0.358) performed worst.
Despite similar overall scores, the models excelled in different roles.
For Bully Assistant, the rarest role and thus the most difficult for fine-tuned models to identify, Claude Sonnet 4.5 achieved a macro F1 of 0.584, and Grok 4.1 Fast Reasoning followed at 0.548.
For Aggressive Victim, the second-rarest role, Grok 4.1 Fast Reasoning scored 0.577, well above the next best, GPT-5 Mini (0.444).
This suggests model selection should reflect which role is most important to classify correctly.
Given its best overall performance, we selected Grok 4.1 Fast Reasoning to produce the augmented sessions and for the extended context window experiment.
\begin{table*}[h]
\caption{Cross-model comparison. This table reports the zero-shot and fine-tuning macro, weighted, and per-role F1 scores. Zero-shot results are the average over eight replicated experimental runs, each based on 525 randomly selected comments (exactly 75 per role). Fine-tuning results are averaged across 5-fold stratified, session-grouped cross-validation. The asterisks (*) mark prior work, and the bold values highlight the best score in each column.}
\label{tab:f1-scores}
\centering
\begin{tabular}{@{}l
    S[table-format=1.3]
    S[table-format=1.3]
    S[table-format=1.3]
    S[table-format=1.3]
    S[table-format=1.3]
    S[table-format=1.3]
    S[table-format=1.3]
    S[table-format=1.3]
    S[table-format=1.3]@{}}
\toprule
\multicolumn{10}{c}{Zero-Shot} \\
\midrule
{Model}
    & {\makecell{Macro}}
    & {\makecell{Weighted}}
    & {\makecell{B}}
    & {\makecell{BA}}
    & {\makecell{AV}}
    & {\makecell{NAV}}
    & {\makecell{AD}}
    & {\makecell{NAD}}
    & {\makecell{PB}} \\
\cmidrule(l{2pt}r{2pt}){1-1}
\cmidrule(l{2pt}r{2pt}){2-3}
\cmidrule(l{2pt}r{2pt}){4-10}
Grok 4.1 Fast Reason    & {\bfseries 0.504} & {\bfseries 0.504} & 0.340 & 0.548 & {\bfseries 0.577} & {\bfseries 0.367} & {\bfseries 0.550} & 0.585 & 0.560 \\
GPT-5 Mini              & 0.482 & 0.482 & 0.425 & 0.569 & 0.444 & 0.213 & 0.478 & {\bfseries 0.632} & 0.610 \\
Claude Sonnet 4.5       & 0.478 & 0.478 & {\bfseries 0.507} & {\bfseries 0.584} & 0.556 & 0.093 & 0.450 & 0.538 & {\bfseries 0.618} \\
Grok 4.1 Fast           & 0.476 & 0.476 & 0.401 & 0.552 & 0.564 & 0.291 & 0.376 & 0.596 & 0.554 \\
Claude Haiku 4.5        & 0.433 & 0.433 & 0.400 & 0.538 & 0.467 & 0.169 & 0.388 & 0.521 & 0.544 \\
GPT-5 Nano              & 0.416 & 0.416 & 0.458 & 0.485 & 0.271 & 0.215 & 0.363 & 0.567 & 0.552 \\
Llama 4 Maverick        & 0.358 & 0.358 & 0.323 & 0.425 & 0.408 & 0.221 & 0.282 & 0.438 & 0.409 \\
Llama 4 Scout           & 0.326 & 0.326 & 0.317 & 0.405 & 0.298 & 0.195 & 0.221 & 0.502 & 0.346 \\
\midrule
\multicolumn{10}{c}{Fine-Tuning} \\
\midrule
{Model}
    & {\makecell{Macro}}
    & {\makecell{Weighted}}
    & {\makecell{B}}
    & {\makecell{BA}}
    & {\makecell{AV}}
    & {\makecell{NAV}}
    & {\makecell{AD}}
    & {\makecell{NAD}}
    & {\makecell{PB}} \\
\cmidrule(l{2pt}r{2pt}){1-1}
\cmidrule(l{2pt}r{2pt}){2-3}
\cmidrule(l{2pt}r{2pt}){4-10}
HateBERT                & {\bfseries 0.327} & {\bfseries 0.703} & {\bfseries 0.638} & {\bfseries 0.040} & 0.084 & 0.144 & 0.295 & 0.276 & 0.809 \\
BERT-base               & 0.318 & 0.698 & 0.607 & 0.017 & 0.069 & 0.143 & 0.295 & 0.281 & 0.814 \\
RoBERTa-base            & 0.311 & 0.677 & 0.579 & 0.014 & 0.081 & 0.136 & 0.290 & {\bfseries 0.284} & 0.793 \\
DeBERTa-v3-base         & 0.306 & 0.641 & 0.515 & 0.035 & {\bfseries 0.092} & 0.155 & {\bfseries 0.307} & 0.279 & 0.761 \\
MetaHateBERT            & 0.305 & 0.680 & 0.554 & 0.031 & 0.064 & {\bfseries 0.157} & 0.269 & 0.249 & 0.811 \\
DistilBERT              & 0.298 & 0.670 & 0.572 & 0.018 & 0.066 & 0.127 & 0.263 & 0.251 & 0.788 \\
TwHIN-BERT-base         & 0.292 & 0.654 & 0.536 & 0.012 & 0.069 & 0.142 & 0.274 & 0.230 & 0.778 \\
Offense-Eval*           & 0.195 & 0.648 & 0.502 & 0.000 & 0.000 & 0.046 & 0.000 & 0.000 & {\bfseries 0.817} \\
Context-Target*         & 0.168 & 0.525 & 0.284 & 0.029 & 0.050 & 0.022 & 0.044 & 0.041 & 0.709 \\
Jacobs*                 & 0.151 & 0.568 & 0.259 & 0.000 & 0.000 & 0.000 & 0.000 & 0.000 & 0.795 \\
\bottomrule
\end{tabular}
\end{table*}

\begin{figure}[h]
    \centering
    \begin{minipage}[t]{0.48\columnwidth}
        \centering
        \includegraphics[width=\linewidth]{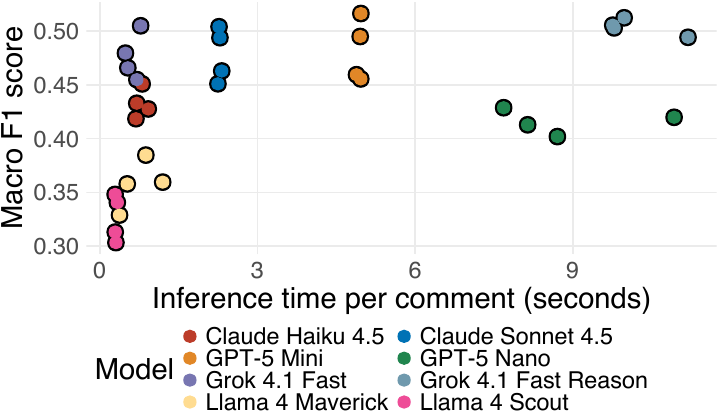}
        \caption{Zero-shot inference versus macro F1 score, colored by model.}
        \label{fig:zero_shot_inference_time}
    \end{minipage}
    \hfill
    \begin{minipage}[t]{0.48\columnwidth}
        \centering
        \includegraphics[width=\linewidth]{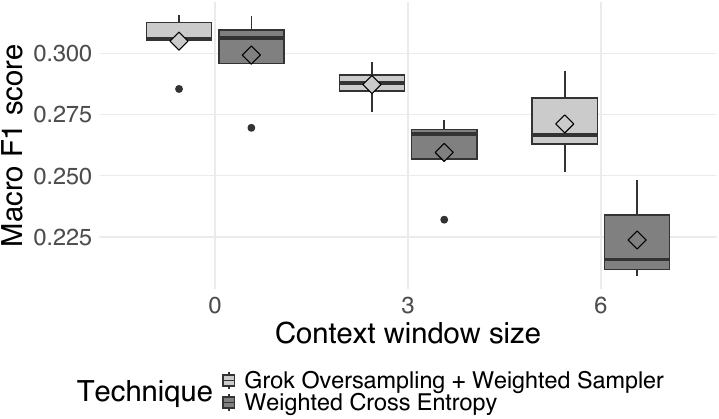}
        \caption{Fine-tuning optimal configuration, colored by technique.}
        \label{fig:fine_tune_window_technique}
    \end{minipage}
\end{figure}

Fig. \ref{fig:zero_shot_inference_time} presents the individual macro F1 scores of each run plotted against average time to inference.
Most points cluster in the top-left corner, though as inference time increased, model performance stayed relatively flat.
This shows that models with reasoning behavior did not outright perform better.
Moreover, at more than 9 seconds per classification, flagship models would be impractically slow in applications where near-real-time results are desired.
Importantly, Grok 4.1 Fast, without reasoning enabled, had nearly identical performance while being faster than its reasoning-enabled counterpart.
However, we observed that both Grok variants and the Llama models tended to hallucinate, which we penalized as incorrect classifications.

\begin{figure*}[h]
  \centering
  \includegraphics[]{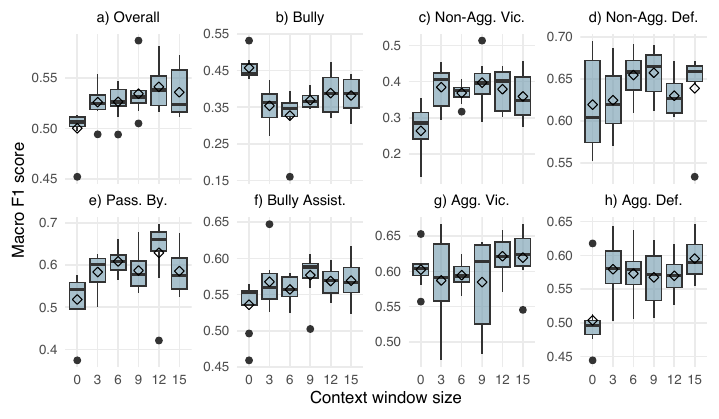}
    \caption{Zero-shot extended-context comparison. This figure demonstrates that varying the size of Grok 4.1 Fast Reasoning's context window presents a classification-performance trade-off across cyberbullying roles. Box-and-whisker plots (rhombus = mean) show the overall macro-F1 score and per-role F1 scores. Per box metrics were computed from eight replicate runs of 525 randomly sampled comments (exactly 75 per role).}
  \label{fig:grok_extended_context}
\end{figure*}

\BfPara{Zero-shot: Extended Context Window}
Fig. \ref{fig:grok_extended_context} shows the results of modifying Grok 4.1 Fast Reasoning's context window.
In general, Grok benefits from an increase in the context window; moving from zero context to a context window of 12 increased the macro F1 score from 0.500 to 0.541, but beyond the initial three-comment context window, there are diminishing returns.
This result is counterintuitive.
Ideally, more context should increase the likelihood of an accurate assessment.
Focusing on per-role F1 scores partially explains this finding.
For Passive Bystander, there is a clear upward trend as the model receives more context.
For the Aggressive Defender and Non-Aggressive Victim roles, there is an immediate level shift in F1 score for a window size of three, then the scores remain flat.
For Bully Assistant and Non-Aggressive Defender, model performance peaks at nine comments.
Non-Aggressive Victim performance is nearly constant, with a minor increase at a window size of 12.
For Bully, the model performs best without any context when classifying this role.
Hence, the size of the context window should be chosen to reflect which roles are essential to identify accurately.

\BfPara{Fine-tuning: Optimal Configuration}
Fig. \ref{fig:fine_tune_window_technique} reports the macro F1 score as the context window size varies across two oversampling techniques: class-weighted cross-entropy and Grok oversampling with a weighted random sampler.
The best five-fold average macro F1 score of 0.311 (average weighted F1 of 0.682) is obtained with text oversampling and a context window of size zero.
Weighted cross-entropy also favored a window of size zero, with its best average macro F1 being 0.299.
Unlike the zero-shot models, with both techniques, as the amount of context increased, the model's classification performance decreased.
Ideally, by increasing the number of comments available to the model, it would learn how context influences the bullying-role label.
As stated in Section \ref{sec:methods}, the 75th token-length quantile across the dataset was 188 tokens, well below the tested model's input capacity of 512 tokens.
These macro F1 scores suggest that, for fine-tuning, the standalone labels are too noisy and that the noise carries over into the augmented examples produced by Grok.

\BfPara{Fine-tuning: Model Comparison}
Using the best configuration—Grok 4.1 Fast Reasoning for augmentation with a size zero context window—Table \ref{tab:f1-scores} reports the classification performance of LoRA-adapted pre-trained models. HateBERT is the strongest performer, with a mean macro F1 of 0.327 (weighted F1: 0.703). HateBERT's pretraining on aggressive language appears to have boosted its performance in classifying the most aggressive roles, i.e., Bully and Bully Assistant. Despite the use of text oversampling, the Bully Assistant role remained rare in training, and all models struggle to detect it. Expanding the dataset to address the deficiency with human annotators would be prohibitively expensive, as this nuanced role requires careful examination to uncover.

Table \ref{tab:f1-scores} also includes previously proposed role-detection models, of which Offense-Eval (macro F1: 0.195, weighted F1: 0.648) is the strongest performer. These prior models average 0.13 lower in macro F1 than our fine-tuned models and hence serve as baselines for assessing the gains from weighted cross-entropy and text oversampling. However, except on Passive Bystander, the best fine-tuned models matched or underperformed the zero-shot prompted models—most notably on Bully Assistant, where Grok 4.1 Fast Reasoning achieved a per-class F1 of 0.575 (Fig.~\ref{fig:grok_extended_context}), far exceeding any fine-tuned model.

\BfPara{Limitations}
We supplemented an older dataset because collecting social media data after the 2018 Cambridge Analytica scandal poses well-documented challenges~\cite{trezza_scrape_2023}. The EU's Digital Services Act requires very large online platforms to grant researchers access, but compliance is mostly superficial and contradicts researchers' needs~\cite{mimizukaPostPostAPIAgeStudying2025}. We also did not explore alternative prompt designs, which influence model performance~\cite{kazemi_synthetic_2025}, or alternative fine-tuning architectures, such as Longformer~\cite{longformer}. Finally, our zero-shot, full-factorial experiment revealed an unexplored interaction effect between model choice and context length; that is, each model benefits differently from the amount of context.

\section{Conclusion} \label{sec:conclusion}
Accurately identifying distinct cyberbullying roles in interactions is critical for building better tools that support social media users. In this paper, we extend a previously collected cyberbullying dataset by integrating comment-level cyberbullying role labels that distinguish aggressive from nonaggressive variants of previously established roles. With this dataset, we (1) determined how to best organize human-provided cyberbullying labels through an empirical study on zero-shot classification, (2) benchmarked zero-shot performance across commercial API-based language models, and (3) fine-tuned pre-trained models on our proposed fine-grained cyberbullying roles to compare them with their commercial counterparts. Our results show that Grok 4.1 Fast Reasoning outperformed all other commercial language models on this task, with a macro F1 score of 0.504 (weighted F1 of 0.504). Grok also outperformed the best fine-tuned model, HateBERT with text oversampling (macro F1: 0.327; weighted F1: 0.703). However, our findings reveal that models vary in how well they identify specific roles and that context shapes their predictions. 
In future work, we plan to revisit the premise of this study while considering multiple platforms with current-day thread-reply data, newer models, and alternative prompts. In particular, we want to explore the nuances of where and why commercial models and human annotators differ in cyberbullying-related classifications.


\section{Acknowledgements}

This work was supported by National Science Foundation Awards No. 2435164 and No. 2435165, a Google Award for Inclusion Research, and a Lambda Research Grant.

\bibliographystyle{splncs04}
\bibliography{references}

\end{document}